\documentclass{article}

\usepackage{arxiv}

\usepackage[utf8]{inputenc} 
\usepackage[T1]{fontenc}    
\usepackage{hyperref}       
\usepackage{url}            
\usepackage{booktabs}       
\usepackage{amsfonts}       
\usepackage{nicefrac}       
\usepackage{microtype}      
\usepackage{lipsum}		
\usepackage{graphicx}
\usepackage{natbib}
\usepackage{doi}
\usepackage{tikz}
\usepackage{amssymb}
\usepackage{amstext}
\usepackage{amsmath}
\usepackage{amsthm}

\title{Strategic Perspective Activation in Argumentation: Removal versus Reversal of Blocked Attacks}

\author{%
  \href{https://orcid.org/0009-0001-4524-5488}{\includegraphics[scale=0.06]{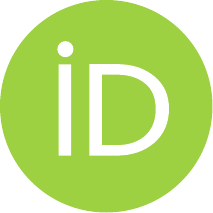}\hspace{1mm}Albert Sadowski} \\
  Faculty of Electronics and Information Technology \\
  Warsaw University of Technology \\
  Warsaw, Poland \\
  \texttt{albert.sadowski.stud@pw.edu.pl} \\
  \And
  \href{https://orcid.org/0000-0003-4534-8652}{\includegraphics[scale=0.06]{orcid.pdf}\hspace{1mm}Jaros{\l}aw A. Chudziak} \\
  Faculty of Electronics and Information Technology \\
  Warsaw University of Technology \\
  Warsaw, Poland \\
  \texttt{jaroslaw.chudziak@pw.edu.pl} \\
}

\date{}

\renewcommand{\headeright}{}
\renewcommand{\undertitle}{}
\renewcommand{\shorttitle}{Strategic Perspective Activation in Argumentation}

\theoremstyle{plain}
\newtheorem{theorem}{Theorem}
\newtheorem{proposition}{Proposition}
\newtheorem{lemma}{Lemma}
\newtheorem{corollary}{Corollary}
\newtheorem{observation}{Observation}
\theoremstyle{definition}
\newtheorem{definition}{Definition}

\newcommand{\Args}{\mathcal{A}}
\newcommand{\Contexts}{\mathcal{C}}
\newcommand{\Persps}{\Pi}
\newcommand{\src}{\mathit{src}}
\newcommand{\val}{\mathit{val}}
\newcommand{\Drem}{D^{\mathrm{rem}}}
\newcommand{\Drev}{D^{\mathrm{rev}}}
\newcommand{\grounded}{\mathsf{gr}}
\newcommand{\complete}{\mathsf{comp}}
\newcommand{\pref}{\mathsf{pref}}
\newcommand{\stable}{\mathsf{stb}}
\newcommand{\AM}{\textsc{AM}}

\begin{document}
\maketitle

\begin{abstract}
	Many decisions are made by weighing a fixed set of arguments, while the perspectives that take part in the evaluation vary. An agent who controls which perspectives are active can change the outcome without changing any argument. We study this lever in perspective-labeled argumentation frameworks, where the agent chooses the active perspectives and an institution fixes their priority. Switching a perspective off blocks its attacks. A blocked attack can be removed, or reversed against its source; we read reversal as a burden-of-proof rule. In a four-argument review, the target is rejected under every priority while its own perspective is active, but can be accepted by switching that perspective off under suitable priorities. Removal deletes the attacks of silenced arguments and can accept arguments that attack each other. Reversal keeps extensions conflict-free, turns silenced objections against their source, and reaches an outcome that no value-based audience reaches. Under a constant priority, active arguments have the same grounded, complete, and preferred acceptance status under both readings. Deciding whether a winning choice exists is, under both readings, NP-complete for credulous acceptance under grounded, stable, and preferred semantics. Without mandatory perspectives, silencing every perspective always wins under removal, but not under reversal.
\end{abstract}


\section{\uppercase{Introduction}}
\label{sec:intro}

Many decisions are made by weighing arguments. A design review weighs claims about a proposed change, and an audit weighs evidence about a process. A growing number of multi-agent AI systems also let several agents argue before an answer is chosen \citep{du2024,baba2026}. The outcome then depends on the arguments, but also on who takes part in the evaluation. This paper studies the second factor.

Formal argumentation models such decisions as a graph \citep{dung1995}. Each node is an argument, and an arrow from one argument to another is an attack, that is, an objection. The model leaves aside how an argument is phrased and asks which arguments can be accepted. Roughly, an argument is accepted if every objection against it is answered by an accepted argument. An argument without objections is thus accepted, the arguments it attacks are rejected, and this can reinstate other arguments. A \emph{semantics} makes this idea precise. An overview of such models and their uses in AI is given in \citep{atkinson2017}. Value-based and preference-based frameworks add that the priorities of the evaluator decide which attacks succeed \citep{benchCapon2003,Amgoud2002}.

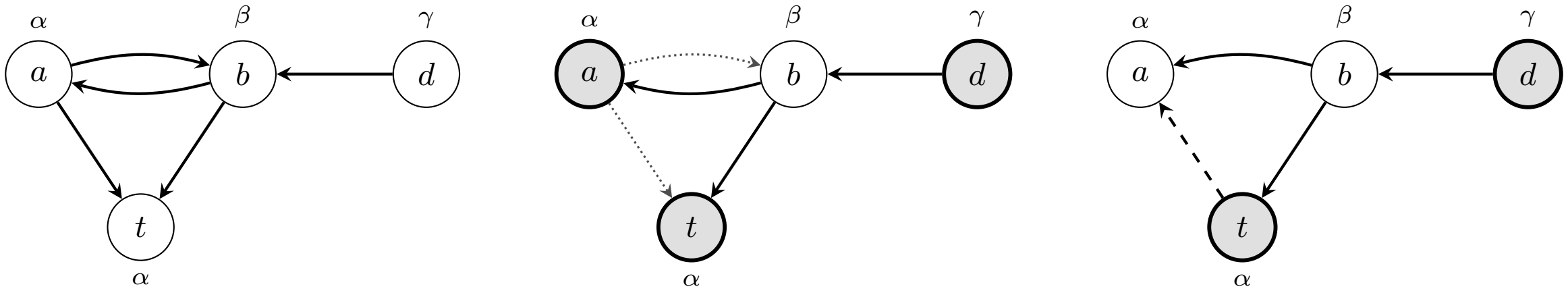
\begin{figure*}[t]
\centering
\begin{tikzpicture}[>=stealth,
  arg/.style={circle, draw, minimum size=6.5mm, inner sep=0pt, font=\small},
  win/.style={arg, fill=black!12, line width=1.1pt},
  att/.style={->, thick},
  blk/.style={->, densely dotted, semithick, draw=black!70},
  rvs/.style={->, thick, dashed},
  per/.style={font=\scriptsize},
  subcap/.style={font=\small}]
  \begin{scope}
    \node[arg] (a1) at (0,1.5) {$a$};
    \node[arg] (b1) at (2,1.5) {$b$};
    \node[arg] (d1) at (3.8,1.5) {$d$};
    \node[arg] (t1) at (1,0) {$t$};
    \node[per, anchor=south] at (a1.north) {$\alpha$};
    \node[per, anchor=south] at (b1.north) {$\beta$};
    \node[per, anchor=south] at (d1.north) {$\gamma$};
    \node[per, anchor=north] at (t1.south) {$\alpha$};
    \draw[att] (a1) to[bend left=15] (b1);
    \draw[att] (b1) to[bend left=15] (a1);
    \draw[att] (a1) -- (t1);
    \draw[att] (b1) -- (t1);
    \draw[att] (d1) -- (b1);
    \node[subcap] at (1.9,-0.95) {(a) Attacks};
  \end{scope}
  \begin{scope}[xshift=5.4cm]
    \node[win] (a2) at (0,1.5) {$a$};
    \node[arg] (b2) at (2,1.5) {$b$};
    \node[win] (d2) at (3.8,1.5) {$d$};
    \node[win] (t2) at (1,0) {$t$};
    \node[per, anchor=south] at (a2.north) {$\alpha$};
    \node[per, anchor=south] at (b2.north) {$\beta$};
    \node[per, anchor=south] at (d2.north) {$\gamma$};
    \node[per, anchor=north] at (t2.south) {$\alpha$};
    \draw[blk] (a2) to[bend left=15] (b2);
    \draw[att] (b2) to[bend left=15] (a2);
    \draw[blk] (a2) -- (t2);
    \draw[att] (b2) -- (t2);
    \draw[att] (d2) -- (b2);
    \node[subcap] at (1.9,-0.95) {(b) Removal, $\rho=\{\beta,\gamma\}$};
  \end{scope}
  \begin{scope}[xshift=10.8cm]
    \node[arg] (a3) at (0,1.5) {$a$};
    \node[arg] (b3) at (2,1.5) {$b$};
    \node[win] (d3) at (3.8,1.5) {$d$};
    \node[win] (t3) at (1,0) {$t$};
    \node[per, anchor=south] at (a3.north) {$\alpha$};
    \node[per, anchor=south] at (b3.north) {$\beta$};
    \node[per, anchor=south] at (d3.north) {$\gamma$};
    \node[per, anchor=north] at (t3.south) {$\alpha$};
    \draw[att] (b3) to[bend right=15] (a3);
    \draw[rvs] (t3) -- (a3);
    \draw[att] (b3) -- (t3);
    \draw[att] (d3) -- (b3);
    \node[subcap] at (1.9,-0.95) {(c) Reversal, $\rho=\{\beta,\gamma\}$};
  \end{scope}
\end{tikzpicture}
\caption{The review. (a) The attacks; Greek letters give the source perspective of each argument. (b) The removal framework for the activation $\rho=\{\beta,\gamma\}$ and the priority $\pi(\alpha)=1$, $\pi(\beta)=2$, $\pi(\gamma)=3$: the blocked attacks of $\alpha$ (dotted) are deleted. (c) The reversal framework for the same context, showing only its defeats: the blocked attack $(a,t)$ becomes the defeat $(t,a)$ (dashed), and the blocked attack $(a,b)$ becomes $(b,a)$, which is already present. Shaded arguments form the unique extension.}
\label{fig:example}
\end{figure*}

Consider a team that proposes to migrate a production service. Four arguments are on the record (Figure~\ref{fig:example}). The proposal $t$ recommends migration to the new path to reduce tail latency. A benchmark doubt $a$, raised in the same performance track, assumes that most requests will stay on the existing cached path, so migration offers little benefit. A cutover objection $b$, raised in the reliability track, assumes that most requests will instead use the new path, making cutover risky. These forecasts concern the same traffic and are incompatible, so $a$ and $b$ attack each other. Both attack the proposal. A funded rollback plan $d$, raised in the finance track, mitigates the cutover risk. These arguments remain on the record throughout the review. What varies is which perspectives may press their objections.

The sponsor of the proposal cannot change how a track ranks its concerns. The reliability track always puts stability first. But the sponsor often has some influence on which tracks are convened. This is a lever over the outcome that needs no new argument, no hidden argument, and no change to any argument. Standard argumentation has no parameter for it, since one framework is evaluated as given. A value-based audience comes closer, because each audience induces its own pattern of defeats. But an audience reranks values; it cannot switch one off \citep{benchCapon2003}.

The question is not specific to argumentation. Whoever selects a panel or sets an agenda can influence a decision without changing anybody's opinion. Voting theory calls this \emph{control}: the chair changes the structure of an election, for example by adding or removing candidates or voters, and the complexity of finding such a move has been studied \citep{bartholdi1992}. We ask a similar question for decisions based on arguments. It is relevant for review boards and audits, and for multi-agent AI systems that choose which agents to consult. These settings are our motivation; we do not test the model on them.

Switching a track off also raises a modelling question. Its attacks are blocked, but what happens to a blocked attack? Preference-based argumentation offers two standard answers \citep{kaci2021}. Under \emph{removal}, the blocked attack is deleted \citep{Amgoud2002}. Under \emph{reversal}, it is turned around, so the conflict is resolved in favour of the attacked argument \citep{amgoud2014}. Both readings are well studied for a fixed preference. In our setting, an attack can also be blocked because its track is absent. We read reversal as a rule on the burden of an objection: an objection that its track does not carry is decided against the objector.

This paper asks three questions. If an agent can choose which perspectives are active, can it get its target argument accepted? How hard is it to find such a choice? And how do the answers depend on whether blocked attacks are removed or reversed?

We work with context-dependent argumentation frameworks, in which a defeat function decides, per context, which attacks succeed \citep{sadowskiSafa2026}. We use a form in which every argument has a source perspective. The agent chooses the active perspectives; the institution fixes their priority and may make some perspectives mandatory.

The paper makes three contributions. First, we show that activation can achieve what reranking the perspectives cannot (Section~\ref{sec:example}). In the review, the proposal is rejected under every priority while the performance track is active. It can be accepted when the sponsor keeps this track, its own track, out of the review, and we characterise the priorities that allow this escape. Second, we show that the reading changes what the agent can reach and at what cost (Section~\ref{sec:readings}). Removal filters attacks as an audience does: it only takes away the attacks of the silenced side. But it can accept two arguments that attack each other. Reversal keeps extensions conflict-free, but it turns silenced objections against their source. In the review, it also reaches an outcome that no audience and no removal reaches. For grounded, complete, and preferred semantics under a constant priority, the readings can disagree about the target only when its own perspective is silenced. Third, we show that choosing well is hard in general (Section~\ref{sec:complexity}). Under both readings, deciding whether a winning choice exists is NP-complete for credulous acceptance under grounded, stable, and preferred semantics. For grounded semantics, it is tractable when few perspectives are optional. Under removal, silencing every perspective always wins, so an institution must rule this move out. Under reversal, no such rule is needed.

\section{\uppercase{Background}}
\label{sec:background}

This section recalls the notions that our model builds on. We start with abstract argumentation frameworks and their semantics. We then turn to values and preferences, which decide whether an attack succeeds, and to removal and reversal, the two standard ways to treat a blocked attack.

\subsection{Abstract Argumentation}

Abstract argumentation asks which arguments can be accepted together. Informally, a set of arguments is a reasonable position if its members do not attack each other and it answers every attack on them. Suppose that all attacks in Figure~\ref{fig:example}(a) count. Then $\{a,d\}$ is such a position: nothing attacks $d$, and the only attacker of $a$ is $b$, which $d$ attacks. The set $\{t\}$ is not, because it does not answer $a$ and $b$.

An argumentation framework is a pair $\langle \Args, D \rangle$ of a finite set of arguments $\Args$ and a relation $D \subseteq \Args \times \Args$ \citep{dung1995}. We call the pairs in $D$ \emph{defeats}, because later $D$ will be computed from an attack relation. A set $S \subseteq \Args$ is \emph{conflict-free} if no member of $S$ defeats a member of $S$. It \emph{defends} an argument $x$ if every defeater of $x$ is defeated by some member of $S$. A conflict-free set that defends all its members is \emph{admissible}. A \emph{complete} extension is an admissible set that contains every argument it defends. The \emph{grounded} extension is the least complete extension; it is unique and can be computed in polynomial time. A \emph{preferred} extension is a maximal admissible set, and a \emph{stable} extension is a conflict-free set that defeats every argument outside it \citep{dung1995,baroni2018}. So the grounded extension is the most cautious choice, while a preferred extension accepts as much as it can defend.

For a semantics $\sigma \in \{\grounded, \complete, \pref, \stable\}$, an argument is \emph{credulously} $\sigma$-accepted if it belongs to some $\sigma$-extension, and \emph{skeptically} $\sigma$-accepted if it belongs to all of them. If no stable extension exists, skeptical stable acceptance holds vacuously for every argument. Credulous complete and credulous preferred acceptance coincide with membership in some admissible set, and skeptical complete acceptance coincides with grounded acceptance. If $D$ has no cycle, the grounded extension is the unique complete, preferred, and stable extension \citep{dung1995}.

\subsection{Values, Preferences, and Blocked Attacks}

Not every objection has the same force for every evaluator. If stability matters more than speed, an objection based on speed may fail against a claim based on stability. A value-based argumentation framework (VAF) extends a framework $\langle \Args, R \rangle$ of arguments and attacks with a set of values $V$ and a map $\val \colon \Args \to V$ \citep{benchCapon2003}. An \emph{audience} is an ordering $\succ$ on $V$. Bench-Capon uses strict total orders; our results also hold for strict partial orders. An attack $(x,y) \in R$ succeeds as a defeat for an audience iff $\val(y) \nsucc \val(x)$. So an attack fails only if its target carries a strictly preferred value, and the defeats of every audience form a subset of $R$. Two consequences matter below. An attack between two arguments with the same value succeeds for every audience. And for every audience, at least one direction of a mutual attack succeeds. Acceptance under some or all audiences is well studied \citep{benchCapon2007audiences}, and deciding whether some audience accepts a given argument is NP-complete \citep{dunneBenchCapon2004}.

Preference-based frameworks start from attacks and a preference over arguments, and reduce the two to defeats \citep{Amgoud2002}. If $x$ attacks $y$ but $y$ is strictly preferred to $x$, the attack is blocked. The two simplest reductions treat a blocked attack differently. \emph{Removal} deletes it, as a VAF does. \emph{Reversal} replaces it by $(y,x)$ \citep{amgoud2014}. Removal has a known defect: an extension may contain both $x$ and $y$ although $x$ attacks $y$ \citep{amgoudVesic2011}. At the structured level this yields inconsistent conclusions, which violates the rationality postulates \citep{caminadaAmgoud2007}. Reversal is one repair. ASPIC$^+$ takes another route and defines conflict-freeness over attacks rather than defeats \citep{PrakkenModgil2013}. These and further reductions have been compared through principles \citep{kaci2021}.

\section{\uppercase{Perspective Activation}}
\label{sec:model}

In our model, a context decides which attacks succeed, and a reading says what happens to the blocked ones. Contexts come from perspectives and a priority, and the agent chooses which perspectives are active.

\subsection{Two Readings of a Blocked Attack}

A \emph{context-dependent argumentation framework} (CDAF) is a tuple $\langle \Args, R, \Contexts, \delta \rangle$, where $\Args$ is a finite set of arguments, $R \subseteq \Args \times \Args$ is the attack relation, $\Contexts$ is a finite set of contexts, and $\delta \colon \Contexts \times R \to \{0,1\}$ is a defeat function \citep{sadowskiSafa2026}. An attack $(x,y)$ \emph{succeeds} in a context $c$ if $\delta(c,(x,y)) = 1$, and it is \emph{blocked} in $c$ otherwise. The attacks are fixed, and the context decides which of them count. Each context induces an ordinary framework, and the two readings of a blocked attack give two such frameworks.

\begin{definition}[Induced frameworks]
\label{def:induced}
For a context $c$, the \emph{removal framework} is $\langle \Args, \Drem_c \rangle$ and the \emph{reversal framework} is $\langle \Args, \Drev_c \rangle$, where
\begin{align}
\Drem_c &= \{(x,y) \in R : \delta(c,(x,y)) = 1\}, \label{eq:rem}\\
\Drev_c &= \Drem_c \cup \{(y,x) : (x,y) \in R \setminus \Drem_c\}. \label{eq:rev}
\end{align}
\end{definition}

Under removal, $\Drem_c \subseteq R$, as for an audience. Under reversal, a blocked attack keeps its conflict, but the conflict is resolved in favour of the attacked argument. The $\sigma$-extensions of $c$ under a reading are the $\sigma$-extensions of the corresponding framework.

\begin{proposition}
\label{prop:cf}
Under reversal, every set that is conflict-free in $\langle \Args, \Drev_c \rangle$ is conflict-free with respect to $R$. In particular, no extension contains both ends of an attack.
\end{proposition}

\begin{proof}
Let $(x,y) \in R$. If the attack succeeds in $c$, then $(x,y) \in \Drev_c$. If it is blocked, then $(y,x) \in \Drev_c$. Either way, a set that contains $x$ and $y$ is not conflict-free in $\langle \Args, \Drev_c \rangle$.
\end{proof}

Under removal the property fails. In the example of Section~\ref{sec:example}, removal accepts $a$ and $t$ together, although $a$ attacks $t$.

\subsection{Perspectives, Priorities, and the Agent's Choice}

In a CDAF, $\delta$ is given attack by attack. We now derive it from simpler parts. Every argument has a source perspective, such as a review track. A context activates some perspectives and ranks them.

\begin{definition}[Perspective-labeled framework]
\label{def:plf}
A \emph{perspective-labeled framework} is a tuple $\langle \Args, R, \Persps, \src \rangle$, where $\Args$ and $R$ are as above, $\Persps$ is a finite set of perspectives, and $\src \colon \Args \to \Persps$ maps each argument to its source. A \emph{context} is a pair $c = (\rho, \pi)$ of an \emph{activation} $\rho \subseteq \Persps$ and a \emph{priority} $\pi \colon \Persps \to \mathbb{N}$, where larger numbers mean higher priority and ties are allowed. The defeat function is
\begin{equation}
\label{eq:delta}
\begin{split}
\delta(c,(x,y)) = 1 \ \text{iff}\ & \src(x) \in \rho \\
\text{and}\ & \pi(\src(x)) \geq \pi(\src(y)).
\end{split}
\end{equation}
\end{definition}

We write $\Drem_{\rho,\pi}$ and $\Drev_{\rho,\pi}$ for the induced relations, and we drop $\pi$ when it is fixed. So an attack succeeds when its source is active and ranks at least as high as the source of its target. Ties go to the attacker. As a result, attacks inside an active perspective always succeed, just as attacks inside one value do in a VAF. We call an argument \emph{active} if its perspective is in $\rho$.

\paragraph{The action space.} All contexts share the arguments and the attacks, so the agent chooses among the induced frameworks of one object. The arguments, the attacks, the sources, and the priority are fixed by the institution before the agent moves. The agent chooses $\rho$, that is, which perspectives take part. The institution may also fix a set $M \subseteq \Persps$ of \emph{mandatory} perspectives, such as a review track that is always convened. The agent then chooses $\rho$ with $M \subseteq \rho \subseteq \Persps$. With full activation $\rho = \Persps$ and a priority without ties, an attack succeeds exactly when the audience given by $\pi$ lets it succeed, with perspectives as values. The agent's extra power is to switch perspectives off.

\paragraph{Design choices.} We have a procedure with three steps in mind. First, all tracks file their claims, which go on the record. Second, some tracks are convened. Third, only the convened tracks may press their objections. An absent track therefore loses the power to object, but its claims are not withdrawn: arguments of inactive perspectives stay in the framework and can still be accepted. The priority is a policy of the institution, so it protects a target whether or not the track of the target is convened. For this reason, activation gates the attacker only. If it also gated the target, switching off an optional target perspective would make the target undefeated under removal. Excluding arguments from the record is a different lever, studied for dynamic and control argumentation frameworks \citep{rotstein2010Dynamic,Dimopoulos2018}. It would delete the target in our example, where the winning move switches off the target's own perspective.

\begin{observation}
\label{obs:silence}
Fix $\pi$ and let $\rho \subseteq \rho' \subseteq \Persps$.
(i) Under removal, $\Drem_{\rho} \subseteq \Drem_{\rho'}$. In particular, $\Drem_{\emptyset} = \emptyset$.
(ii) Under reversal, if $\src(x) \notin \rho$, then every attack $(x,y) \in R$ contributes the defeat $(y,x)$ to $\Drev_{\rho}$. In particular, $\Drev_{\emptyset} = R^{-1}$.
\end{observation}

\begin{proof}
(i) By (\ref{eq:delta}), an attack that succeeds under $\rho$ also succeeds under $\rho'$, and no attack succeeds under $\emptyset$. (ii) If $\src(x) \notin \rho$, the attack $(x,y)$ is blocked, and (\ref{eq:rev}) adds $(y,x)$.
\end{proof}

The observation concerns defeats, not acceptance, since an extra defeat can hurt or help an argument. Under removal, switching a perspective off only deletes the defeats of its arguments, and nobody gains a defeat on them. Under reversal, the same move turns each of their attacks into a defeat against them. We call this the \emph{cost of silencing}.

\subsection{What a Blocked Attack Means}
\label{sec:meaning}

Reversal is standard when an attack is blocked by a preference \citep{amgoud2014}. In our model an attack can also be blocked because its perspective is absent, and this case needs its own justification. We read every attack as an objection that its source perspective must carry. A perspective carries an objection if it takes part and is not outranked by the perspective of the target. An objection that is not carried has failed, for either reason. The two readings record a failed objection differently. Removal records it as never raised: the conflict stays open, and both claims may stand. Reversal records it as decided against the objector: the conflict is resolved in favour of the challenged claim, as when an issue is decided against the party that bears the burden of proof and does not meet it \citep{gordon2007}. This procedural resolution does not establish factual truth or guarantee acceptance in an extension.

Under both readings, an absent perspective keeps its claims on the record but cannot press its objections. Under reversal, its objections also count against their sources. This is a convention, not a consequence of absence, and it does not suit every procedure. Reversal fits when the procedure must settle every objection, and when it is known in advance that an objection counts against its source unless a participating track carries it. An example is an approval process in which each track must defend its objections at a hearing. Removal fits when conflicts may stay open, and when absence says nothing about the merit of an objection, for example when a track is left out to save time.

One case needs care. In our model the agent switches a track off, and the track may have no say in this. Counting its objections against it is then hard to justify. The model does not record why a track is absent. Reversal is easier to defend when the track could have taken part.

\section{\uppercase{A Review where Reranking Does Not Help}}
\label{sec:example}

We now make the review of the introduction formal. The framework has the arguments $\Args = \{a,b,t,d\}$ of Table~\ref{tab:cast}, the perspectives $\Persps = \{\alpha,\beta,\gamma\}$ for performance, reliability, and finance, the sources $\src(a) = \src(t) = \alpha$, $\src(b) = \beta$, $\src(d) = \gamma$, and the attacks
\begin{equation}
\label{eq:R}
R = \{(a,t), (b,t), (a,b), (b,a), (d,b)\}.
\end{equation}
Figure~\ref{fig:example}(a) draws the framework. The key feature is that $a$ and $t$ share a perspective, so the attack $(a,t)$ is friendly fire from the proposal's own track. The sponsor wants $t$ accepted.

\begin{table}[h]
\caption{The claims of the review.}
\label{tab:cast}
\centering
\small
\begin{tabular}{@{}llp{12.0cm}@{}}
\toprule
Arg. & Track & Claim \\
\midrule
$t$ & $\alpha$ (perf.) & the service should migrate to the new path to reduce tail latency \\
$a$ & $\alpha$ (perf.) & most requests will stay on the existing cached path, so migration offers little benefit \\
$b$ & $\beta$ (rel.) & most requests will instead use the new path, making cutover risky \\
$d$ & $\gamma$ (fin.) & a funded rollback plan mitigates cutover risk \\
\bottomrule
\end{tabular}
\end{table}

\begin{proposition}[The trap]
\label{prop:trap}
Let $\alpha \in \rho$. For every priority $\pi$ and under both readings, $t$ belongs to no admissible set of the induced framework. So $t$ is rejected under every semantics $\sigma \in \{\grounded,\complete,\pref,\stable\}$.
\end{proposition}

\begin{proof}
Since $\alpha \in \rho$ and ties go to the attacker, the attack $(a,t)$ succeeds, so $a$ defeats $t$. We first show that $b$ is the only possible defeater of $a$. The only attack on $a$ in $R$ is $(b,a)$. Under reversal, a defeat on $a$ can also come from a blocked attack of $a$. The attack $(a,t)$ is not blocked, and the attack $(a,b)$, if blocked, contributes $(b,a)$ again. So every admissible set $E$ with $t \in E$ must contain $b$. Under reversal this is impossible by Proposition~\ref{prop:cf}, since $(b,t) \in R$. Under removal, $b$ defeats $a$ only if $(b,a)$ succeeds, that is, if $\beta \in \rho$ and $\pi(\beta) \geq \pi(\alpha)$. Since $\src(t) = \alpha$, the attack $(b,t)$ then succeeds as well, so $b$ defeats $t$ and $E$ is not conflict-free. Finally, every complete, preferred, grounded, and stable extension is admissible.
\end{proof}

The only possible defender against $a$ is $b$, which also attacks $t$. Reranking cannot resolve this conflict.

\begin{proposition}[The escape]
\label{prop:escape}
Let $\pi(\alpha) = 1$, $\pi(\beta) = 2$, $\pi(\gamma) = 3$, and $\rho = \{\beta,\gamma\}$. Under every semantics $\sigma \in \{\grounded,\complete,\pref,\stable\}$, the induced framework has a unique extension. It is $\{a,d,t\}$ under removal and $\{d,t\}$ under reversal.
\end{proposition}

\begin{proof}
Since $\alpha \notin \rho$, the attacks $(a,t)$ and $(a,b)$ are blocked. The attacks $(b,t)$ and $(b,a)$ succeed, since $\beta \in \rho$ and $2 \geq 1$, and $(d,b)$ succeeds, since $3 \geq 2$. So $\Drem = \{(b,t),(b,a),(d,b)\}$, and $\Drev = \Drem \cup \{(t,a)\}$, because the reversal of $(a,b)$ is $(b,a)$ again. Both relations are acyclic, so each framework has a unique extension under all four semantics, namely the grounded one. In both frameworks, $d$ is unattacked and belongs to the grounded extension, defeating $b$. Under removal, this defends both $a$ and $t$, yielding $\{a,d,t\}$. Under reversal, $t$ is likewise defended, and its defeat of $a$ yields $\{d,t\}$.
\end{proof}

Deactivating the performance track blocks $(a,t)$, while $d$ defends $t$ against $b$. The readings yield different extensions (Figure~\ref{fig:example}(b) and (c)). Removal accepts the benchmark doubt $a$ together with the proposal that it attacks, while reversal records the doubt as overruled. The institution can block this manipulation by making the performance track mandatory, since Proposition~\ref{prop:trap} then applies to every allowed activation. This safeguard does not work in general: if the threat comes from another track, silencing that track can still help.

\begin{table}[h]
\caption{The grounded extension for every activation, with $\pi(\alpha)=1$, $\pi(\beta)=2$, $\pi(\gamma)=3$. Except for the entry marked $*$, it is the unique complete, preferred, and stable extension. For $*$, the complete extensions are $\emptyset$ and $\{a,d\}$, and $\{a,d\}$ is the unique preferred and stable extension. In every row, $t$ has the same status under all four semantics.}
\label{tab:activations}
\centering
\small
\begin{tabular}{@{}lllc@{}}
\toprule
$\rho$ & Removal & Reversal & $t$ wins \\
\midrule
$\{\alpha,\beta,\gamma\}$ & $\{a,d\}$ & $\{a,d\}$ & no \\
$\{\alpha,\beta\}$ & $\{b,d\}$ & $\{b\}$ & no \\
$\{\alpha,\gamma\}$ & $\{a,d\}$ & $\{a,d\}$ & no \\
$\{\beta,\gamma\}$ & $\{a,d,t\}$ & $\{d,t\}$ & yes \\
$\{\alpha\}$ & $\{a,b,d\}$ & $\emptyset$ ($*$) & no \\
$\{\beta\}$ & $\{b,d\}$ & $\{b\}$ & no \\
$\{\gamma\}$ & $\{a,d,t\}$ & $\{d,t\}$ & yes \\
$\emptyset$ & $\{a,b,d,t\}$ & $\{d,t\}$ & yes \\
\bottomrule
\end{tabular}
\end{table}

Table~\ref{tab:activations} lists all eight activations for this priority. The target wins exactly for $\{\beta,\gamma\}$, $\{\gamma\}$, and $\emptyset$, under both readings. Suppose the institution always convenes the reliability track, so $M = \{\beta\}$. Then the only winning move is $\{\beta,\gamma\}$: convene finance and keep performance out. The next result shows which priorities allow such an escape.

\begin{proposition}[When the escape exists]
\label{prop:condition}
Let $M = \{\beta\}$. Under both readings and for every priority $\pi$, some activation accepts $t$ iff $\pi(\gamma) \geq \pi(\beta)$ or $\pi(\alpha) > \pi(\beta)$.
\end{proposition}

\begin{proof}
Suppose $\pi(\gamma) \geq \pi(\beta)$, and take $\rho = \{\beta,\gamma\}$. The attacks of $\alpha$ are blocked, so $b$ is the only possible defeater of $t$. The attack $(d,b)$ succeeds, and nothing defeats $d$, since nothing attacks $d$ in $R$ and the only attack of $d$ succeeds. So $d$ is accepted, $b$ is defeated, and $t$ is accepted. Suppose $\pi(\alpha) > \pi(\beta)$, and take $\rho = \{\beta\}$. The attacks of $b$ on $a$ and $t$ fail by priority, and the attacks of $a$ fail since $\alpha \notin \rho$, so nothing defeats $t$. Otherwise $\pi(\gamma) < \pi(\beta)$ and $\pi(\alpha) \leq \pi(\beta)$. If $\alpha \in \rho$, Proposition~\ref{prop:trap} applies. If $\alpha \notin \rho$, the attack $(b,t)$ succeeds, and nothing defeats $b$: the attacks $(a,b)$ and $(d,b)$ are blocked, and no attack of $b$ is blocked, so reversal adds no defeat on $b$. So the unattacked $b$ defeats $t$, and no admissible set contains $t$.
\end{proof}

Table~\ref{tab:activations} also illustrates the reading of Section~\ref{sec:meaning}. Under $\{\alpha,\beta\}$, reversal rejects the funded rollback $d$, although finance outranks reliability. The attack $(d,b)$ is an objection of the absent finance track, so reversal resolves this conflict in favour of $b$. Under $\{\beta,\gamma\}$, reversal lets $t$ defeat $a$, although both come from the performance track. The reason is the direction of the attack: $a$ challenges $t$, so $a$ bears the burden, and an absent track carries no objection. Removal leaves both conflicts open: it accepts $d$ next to $b$, and $a$ next to $t$.

An absent track also differs from an excluded argument. With finance absent under $\{\alpha,\beta\}$, $d$ is still evaluated, and the readings disagree about it. If $d$ were excluded instead, both readings would give $\{b\}$, and $d$ would have no status.

\paragraph{Authority and safeguards.} When could a sponsor keep its own track out? One plausible case is recusal: a track that wrote the proposal does not review it, to avoid a conflict of interest. In the example, this reasonable rule also silences the track's own doubt about the proposal. Mandatory tracks are part of our model as the set $M$. A quorum sets a minimum number of active perspectives; the smallest quorum, a nonempty activation, is covered by Theorem~\ref{thm:nomandatory}. Two constraints are outside the model. Convening a track may have a cost, which would limit the agent to activations within a budget. Some tracks may also be controlled by other agents, which would turn the choice into a game.

\section{\uppercase{What the Reading Changes}}
\label{sec:readings}

In the review, the two readings let the target win under the same activations, but with different extensions. This section studies the difference more closely. We first ask which outcomes each reading can reach, compared with value-based audiences. We then ask when the readings agree on an argument, and whether one of them can allow a win that the other does not. We close with two other readings of a blocked attack.

\subsection{Reach}

We compare activation with any \emph{attack filter}, that is, any mechanism whose defeats form a subset of the attacks. Every audience is an attack filter, and so is every removal activation. We compare outcomes, meaning the extensions that a mechanism produces, on the review framework only.

\begin{lemma}[Attack filters]
\label{lem:filter}
Let $\langle \Args, R \rangle$ be the review framework and let $D \subseteq R$.
(i) No complete extension of $\langle \Args, D \rangle$ defeats both $a$ and $b$.
(ii) Some admissible set of $\langle \Args, D \rangle$ contains $a$ or $b$.
\end{lemma}

\begin{proof}
(i) The only attack on $a$ in $R$ is $(b,a)$. So an extension that defeats $a$ contains $b$, and, being conflict-free, it does not defeat $b$. (ii) In $R$, nothing attacks $d$. Four cases cover all $D \subseteq R$. If $(b,a) \notin D$, then $a$ is unattacked and $\{a\}$ is admissible. If $(b,a),(a,b) \in D$, then $\{a\}$ is admissible, since $a$ defeats its only defeater. If $(b,a) \in D$ and $(a,b),(d,b) \notin D$, then $b$ is unattacked and $\{b\}$ is admissible. If $(b,a),(d,b) \in D$ and $(a,b) \notin D$, then $\{a,d\}$ is admissible: $d$ is unattacked, $d$ defends $a$ against $b$, and $R$ has no attack between $a$ and $d$.
\end{proof}

\begin{corollary}
\label{cor:reach}
In the review framework, the following hold.
(i) For every value assignment and every audience, no extension of the VAF defeats both $a$ and $b$, and $a$ or $b$ is credulously accepted under preferred semantics.
(ii) Under removal, the same holds for every activation and every priority.
(iii) Under reversal, the context of Proposition~\ref{prop:escape} yields the unique extension $\{d,t\}$, which defeats both $a$ and $b$.
\end{corollary}

\begin{proof}
In (i) and (ii), the defeats form a subset of $R$, so Lemma~\ref{lem:filter} applies, and every admissible set is contained in a preferred extension. Item (iii) is Proposition~\ref{prop:escape}.
\end{proof}

A filter can defeat an argument only through its attackers in $R$, and the only attacker of $a$ is $b$. Reversal escapes because a blocked attack yields a defeat outside $R$: the proposal $t$, which attacks nothing in $R$, overrules $a$ through the blocked attack $(a,t)$. The winning outcome under removal, $\{a,d,t\}$, is also produced by an audience that gives each argument its own value, ordered $v_t \succ v_d \succ v_a \succ v_b$; the only successful attacks are then $(a,b)$ and $(d,b)$. So the separation of Section~\ref{sec:example} is relative to priorities over perspectives, and finer values let an audience accept $t$. Removal also produces an extension that no audience produces: under $\rho = \{\alpha\}$, its unique extension $\{a,b,d\}$ contains both $a$ and $b$, while every audience lets one direction of their mutual attack succeed.

\subsection{Where the Readings Differ}

\begin{proposition}
\label{prop:agree}
Let $\rho$ be an activation under which every attack with an active source succeeds. This holds for every activation if the priority is constant. Let $\sigma \in \{\grounded,\complete,\pref\}$.
(i) Every active argument has the same credulous and skeptical $\sigma$-status under both readings.
(ii) Every argument that is credulously $\sigma$-accepted under reversal is credulously $\sigma$-accepted under removal.
\end{proposition}

\begin{proof}
Let $\Args_\rho$ be the set of active arguments. All attacks with a source in $\Args_\rho$ succeed, so both readings give the same defeats inside $\Args_\rho$. No defeat points into $\Args_\rho$ from outside: an attack with an inactive source is deleted under removal, and under reversal it becomes a defeat on its own source. So (i) follows from the directionality of the three semantics \citep{baroni2007principles}. For (ii), let $x$ be inactive; otherwise (i) applies. Under removal, $x$ attacks nothing, and its defeaters are its attackers in $\Args_\rho$. Under reversal, $x$ has these defeaters and possibly more. Since defeats into $\Args_\rho$ come only from $\Args_\rho$, an admissible set $S$ with $x \in S$ under reversal gives the admissible set $(S \cap \Args_\rho) \cup \{x\}$ under removal. For grounded semantics, each attacker of $x$ in $\Args_\rho$ is defeated by an active member of the grounded extension under reversal, which by (i) is also in the grounded extension under removal, so $x$ is there too.
\end{proof}

For grounded, complete, and preferred semantics under a constant priority, every winning activation under reversal also wins under removal. The readings can then disagree about a target only if its perspective is inactive. For these semantics, reversal can succeed alone only if priority blocks an attack from an active source. To illustrate disagreement, we extend the review by one more argument of the performance track, $z$: the service should keep the existing path, which already meets the latency target. The proposal challenges this recommendation, so we add the attack $(t,z)$ and set $\src(z) = \alpha$.

\begin{proposition}
\label{prop:disagree}
The two readings can disagree on whether a winning activation exists, in both directions.
\begin{itemize}
\item[(i)] In the extended review with $M = \{\beta\}$ and the priority of Proposition~\ref{prop:escape}, the activation $\{\beta,\gamma\}$ accepts $t$ under removal. Under reversal, no activation accepts $t$, for any priority.
\item[(ii)] Let $\Args = \{t,x,y\}$, $R = \{(x,t),(x,y)\}$, $\src(t) = \src(x) = p$, $\src(y) = q$, $\pi(p) = 1$, $\pi(q) = 2$, and $M = \{p\}$. Under removal, no activation accepts $t$. Under reversal, every activation does.
\end{itemize}
Both statements hold for every semantics $\sigma \in \{\grounded,\complete,\pref,\stable\}$.
\end{proposition}

\begin{proof}
(i) Under removal, $z$ has no outgoing defeat, so it does not affect the status of $t$, and $t$ is accepted under $\{\beta,\gamma\}$ as in Proposition~\ref{prop:escape}. Under reversal, let $\rho$ be any activation. If $\alpha \in \rho$, the attack $(t,z)$ succeeds, so $z$ again has no outgoing defeat, and the proof of Proposition~\ref{prop:trap} applies unchanged. If $\alpha \notin \rho$, the attack $(t,z)$ is blocked and contributes $(z,t)$. Nothing defeats $z$, since the only attack on $z$ is blocked and $z$ attacks nothing in $R$. So $z$ defeats $t$ and cannot be countered, and no admissible set contains $t$.

(ii) For every activation, the attack $(x,t)$ succeeds, since $p \in M$ and ties go to the attacker, and the attack $(x,y)$ is blocked, since $\pi(p) < \pi(q)$. Under removal, $x$ is unattacked and defeats $t$, so no admissible set contains $t$. Under reversal, the blocked attack contributes $(y,x)$. Then $y$ is unattacked and defeats $x$, so the induced framework is acyclic with the unique extension $\{t,y\}$.
\end{proof}

In (i), the difference is the cost of silencing. Under removal, keeping the performance track out also silences the proposal's own objection to $z$, and nothing else happens. Under reversal, this objection is decided against the proposal, so the sponsor loses either way. In (ii), the activation plays no role. The attack $(x,y)$ has an active source but is blocked by priority, so the hypothesis of Proposition~\ref{prop:agree} fails, and reversal favours the agent.

\subsection{Other Readings}
\label{sec:other}

Two other readings deserve a remark. A \emph{hybrid} reading reverses attacks blocked by priority and removes attacks blocked by absence. On the review, it coincides with removal except under $\rho = \{\alpha\}$, where it accepts $t$: the attack $(a,b)$ is reversed, so $b$ defeats $a$, although the reliability track is absent. An ASPIC$^+$-style reading checks conflict-freeness against $R$ and defence against $\Drem$ \citep{PrakkenModgil2013}. Without the conditions that ASPIC$^+$ places on arguments and orderings, a complete extension need not exist, for example under $\rho = \{\beta,\gamma\}$. We focus on the two uniform readings, which always yield an ordinary framework. A principle-based comparison of further readings, in the style of \citep{kaci2021}, is future work.

\section{\uppercase{The Complexity of Perspective Activation}}
\label{sec:complexity}

The strategic question of the example generalises to a decision problem.

\begin{definition}
\label{def:am}
Let $r \in \{\mathrm{rem}, \mathrm{rev}\}$ be a reading and $\sigma$ a semantics. The problem \textsc{Activation-Manipulation}, written $\AM^r_\sigma$, is defined as follows.
\emph{Input:} a perspective-labeled framework $\langle \Args, R, \Persps, \src \rangle$, a priority $\pi$, a set $M \subseteq \Persps$ of mandatory perspectives, and a target $t \in \Args$.
\emph{Question:} is there an activation $\rho$ with $M \subseteq \rho \subseteq \Persps$ such that $t$ is credulously $\sigma$-accepted in $\langle \Args, D^r_{\rho,\pi} \rangle$?
\end{definition}

\begin{proposition}
\label{prop:np}
Under both readings, $\AM^r_\sigma$ is in NP for $\sigma \in \{\grounded,\complete,\pref,\stable\}$. It is NP-hard for $\sigma \in \{\complete,\pref,\stable\}$, already when $\Persps = M$ consists of a single perspective.
\end{proposition}

\begin{proof}
Guess $\rho$ and compute the induced relation in polynomial time. For grounded semantics, compute the grounded extension. For the other semantics, also guess a set that contains $t$, and check that it is admissible, or stable for $\stable$. This suffices, because credulous complete and preferred acceptance coincide with membership in an admissible set. For hardness, let all arguments share one perspective $p$, let $\pi$ be constant, and let $M = \Persps = \{p\}$. The only activation is $\{p\}$, every attack succeeds, and the induced framework is $\langle \Args, R \rangle$ under both readings. So the problem contains credulous acceptance in argumentation frameworks, which is NP-complete for these semantics \citep{dvorak2018complexity}.
\end{proof}

These lower bounds come from the base semantics, since the activation is forced, and they say nothing about the lever. Credulous grounded acceptance is in P, so for grounded semantics the same argument gives no hardness. The next result shows that the choice of activation alone makes the problem hard.

\begin{figure}[t]
\centering
\begin{tikzpicture}[>=stealth,
  arg/.style={circle, draw, minimum size=7mm, inner sep=0pt, font=\scriptsize},
  att/.style={->, thick},
  grd/.style={->, thick, densely dashed}]
  \node[arg] (x1) at (0,2.4) {$x_{v_1}$};
  \node[arg] (n1) at (1.4,2.4) {$x_{\bar{v}_1}$};
  \node[arg] (x2) at (3.2,2.4) {$x_{v_2}$};
  \node[arg] (n2) at (4.6,2.4) {$x_{\bar{v}_2}$};
  \draw[att] (x1) to[bend left=18] (n1);
  \draw[att] (n1) to[bend left=18] (x1);
  \draw[att] (x2) to[bend left=18] (n2);
  \draw[att] (n2) to[bend left=18] (x2);
  \node[arg] (y1) at (1.2,1.1) {$y_1$};
  \node[arg] (y2) at (3.4,1.1) {$y_2$};
  \draw[att] (x1) -- (y1);
  \draw[att] (x2) -- (y1);
  \draw[att] (n1) -- (y2);
  \draw[att] (n2) -- (y2);
  \node[arg] (phi) at (2.3,0) {$\varphi$};
  \draw[att] (y1) -- (phi);
  \draw[att] (y2) -- (phi);
  \node[arg, densely dashed] (z) at (4.3,0) {$z$};
  \node[font=\scriptsize, anchor=west] at (z.east) {guard};
  \draw[grd] (phi) -- (z);
\end{tikzpicture}
\caption{The reduction of Theorem~\ref{thm:grounded} for $\psi = (v_1 \vee v_2) \wedge (\neg v_1 \vee \neg v_2)$, where $\bar{v}$ stands for $\neg v$. Each literal argument has its own perspective, and $y_1$, $y_2$, $\varphi$ share the perspective $p_C$. The guard $z$ and its dashed attack are added in Theorem~\ref{thm:nomandatory}(iii).}
\label{fig:reduction}
\end{figure}
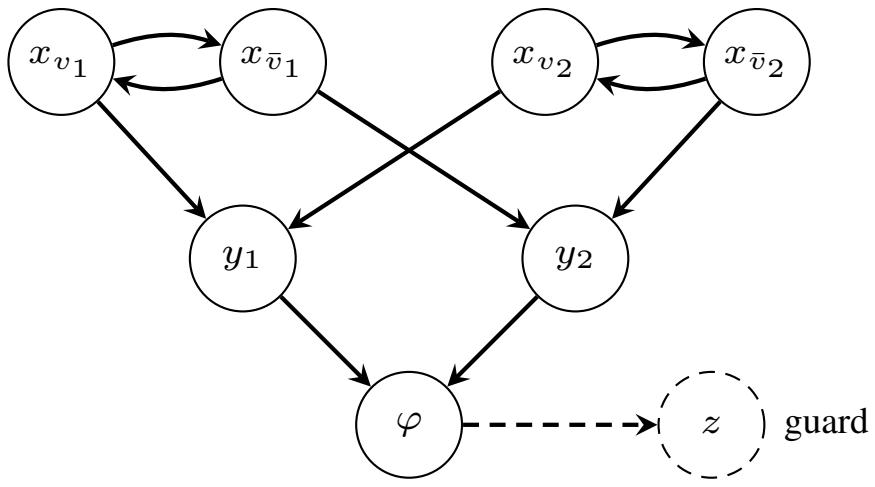

\begin{theorem}
\label{thm:grounded}
Under both readings, $\AM^r_{\grounded}$ is NP-complete. Hardness holds already for a constant priority.
\end{theorem}

\begin{proof}
Membership holds by Proposition~\ref{prop:np}. For hardness, we reduce from 3SAT. The idea is that choosing an activation amounts to choosing a truth assignment (Figure~\ref{fig:reduction}). Let $\psi$ have the variables $v_1,\dots,v_n$ and the clauses $c_1,\dots,c_m$. We build an argument $x_l$ for every literal $l$, an argument $y_j$ for every clause $c_j$, and a target $\varphi$. The attacks are $(x_l, x_{\neg l})$ for every literal $l$, $(x_l, y_j)$ whenever $l$ occurs in $c_j$, and $(y_j, \varphi)$ for every $j$. Every literal argument $x_l$ has its own perspective $p_l$, and the clause arguments and $\varphi$ share the perspective $p_C$. The priority is constant, so an attack succeeds iff the perspective of its source is active. We set $M = \{p_C\}$.

Suppose that an assignment satisfies $\psi$, and let $\rho = \{p_C\} \cup \{p_l : l \text{ is true}\}$. Let $l$ be true. The attack $(x_{\neg l}, x_l)$ is blocked, so it is deleted under removal and becomes a defeat by $x_l$ under reversal. All attacks of $x_l$ succeed. So nothing defeats $x_l$, and $x_l$ belongs to the grounded extension $G$. Every clause $c_j$ contains a true literal $l$, and the successful attack $(x_l, y_j)$ defeats $y_j$. The attacks $(y_j,\varphi)$ succeed, so every defeater of $\varphi$ is defeated by $G$, and $\varphi \in G$.

Conversely, let $\varphi \in G$ for some $\rho \supseteq \{p_C\}$. The defeaters of $\varphi$ are the arguments $y_j$, so $G$ defeats every $y_j$. The only defeats on $y_j$ come from arguments $x_l$ with $l \in c_j$ and $p_l \in \rho$: under reversal nothing else points at $y_j$, because the only attack of $y_j$ succeeds. Hence every clause $c_j$ has some $x_l \in G$ with $l \in c_j$ and $p_l \in \rho$. For such an $x_l$, the perspective $p_{\neg l}$ is inactive. Otherwise $(x_l, x_{\neg l})$ and $(x_{\neg l}, x_l)$ both succeed, all attacks of the two arguments succeed, and nothing else defeats either of them. Such a two-cycle has no member in $G$, which contradicts $x_l \in G$. Let $T = \{l : x_l \in G \text{ and } p_l \in \rho\}$. Then $T$ contains no complementary pair, so it is a consistent partial assignment, and every clause contains a literal of $T$. So every assignment that makes the literals of $T$ true satisfies $\psi$. Under removal, the condition $p_l \in \rho$ in the definition of $T$ is needed: if both $p_l$ and $p_{\neg l}$ are inactive, both literal arguments are unattacked and in $G$, but their attacks on clause arguments are deleted.
\end{proof}

The induced frameworks are ordinary argumentation frameworks, where grounded acceptance is polynomial, so the hardness comes from the choice of activation. The mandatory perspective $p_C$ plays a role in the proof. If the agent could switch $p_C$ off, the attacks on $\varphi$ would be blocked, and $\varphi$ would win trivially. The readings behave differently here.

\begin{theorem}
\label{thm:nomandatory}
Restrict $\AM$ to instances with $M = \emptyset$.
(i) Under removal, every instance is a yes-instance.
(ii) Under removal, if the activation must be nonempty, the problem is NP-complete for $\sigma \in \{\grounded,\complete,\pref,\stable\}$.
(iii) Under reversal, the problem is NP-complete for $\sigma \in \{\grounded,\complete,\pref,\stable\}$, whether or not the activation must be nonempty.
All hardness results hold for a constant priority.
\end{theorem}

\begin{proof}
(i) The activation $\emptyset$ gives $\Drem_{\emptyset} = \emptyset$ by Observation~\ref{obs:silence}, so every argument is unattacked and accepted. Membership in (ii) and (iii) holds by Proposition~\ref{prop:np}.

(ii) For $\sigma \in \{\complete,\pref,\stable\}$, the single-perspective instances of Proposition~\ref{prop:np} have the nonempty activation $\{p\}$ as their only choice. For grounded semantics, take the construction of Theorem~\ref{thm:grounded} and, for every literal perspective $p_l$, add an argument $w_l$ with $\src(w_l) = p_l$, an argument $u_l$ with $\src(u_l) = p_C$, and the attacks $(w_l, \varphi)$ and $(u_l, w_l)$. If $p_C \notin \rho$, then some $p_l \in \rho$, since $\rho$ is nonempty. The attack $(w_l, \varphi)$ succeeds and nothing defeats $w_l$, so $\varphi$ is rejected. If $p_C \in \rho$, each $u_l$ is unattacked and defeats $w_l$, so the new arguments do not affect $\varphi$, and the proof of Theorem~\ref{thm:grounded} applies.

(iii) We add a guard that makes silencing the target's perspective self-defeating. For grounded semantics, take the construction of Theorem~\ref{thm:grounded} and add an argument $z$ with $\src(z) = p_C$ and the attack $(\varphi, z)$. If $p_C \notin \rho$, the attack $(\varphi, z)$ is blocked and contributes $(z,\varphi)$. Nothing defeats $z$, since the only attack on $z$ is blocked and $z$ attacks nothing in $R$. So $z$ is accepted and $\varphi$ is not. If $p_C \in \rho$, the attack $(\varphi, z)$ succeeds, $z$ defeats nothing, and the proof of Theorem~\ref{thm:grounded} applies. For $\sigma \in \{\complete,\pref,\stable\}$, take an argumentation framework $\langle \Args, R \rangle$ and a target $t$, add an argument $z$ and the attack $(t,z)$, and put all arguments in one perspective $p$. For $\rho = \{p\}$, every attack succeeds; since $z$ attacks nothing and is defeated by $t$, a set that contains $t$ is admissible, or stable, iff it is so in $\langle \Args, R \rangle$. For $\rho = \emptyset$, every attack is reversed, so $z$ is unattacked and defeats $t$. Hence the instance is a yes-instance iff $t$ is credulously $\sigma$-accepted in $\langle \Args, R \rangle$, which is NP-hard to decide \citep{dvorak2018complexity}.
\end{proof}

Under removal, the empty activation is a universal winning move, so an institution must rule it out by mandatory perspectives or by requiring a nonempty activation. Under reversal, a guard such as $z$, which attacks nothing and is attacked only by the target, makes the target's own perspective indispensable. The argument $z$ of Proposition~\ref{prop:disagree} plays the same role in the review. Table~\ref{tab:complexity} summarises the bounds.

\begin{table}[h]
\caption{Complexity of $\AM^r_\sigma$ for $\sigma \in \{\grounded,\complete,\pref,\stable\}$, where NP-c means NP-complete. The problem asks for credulous acceptance; exact bounds for skeptical preferred and stable acceptance are open. All hardness results hold for a constant priority. For grounded semantics, the hardness comes from the choice of activation. For the other semantics, it is inherited from credulous acceptance in the nontrivial columns.}
\label{tab:complexity}
\centering
\small
\begin{tabular}{@{}llll@{}}
\toprule
Reading & $M$ given & $M = \emptyset$ & $M = \emptyset$, $\rho \neq \emptyset$ \\
\midrule
Removal & NP-c & trivial & NP-c \\
Reversal & NP-c & NP-c & NP-c \\
\bottomrule
\end{tabular}
\end{table}

Three remarks place these results. First, the hardness for grounded semantics needs many optional perspectives. Let $k = |\Persps \setminus M|$ be the number of optional perspectives, that is, of tracks that are not always convened. A simple procedure tries all $2^k$ activations: for each one, it builds the defeats, computes the grounded extension, and tests whether it contains $t$. This takes $O(2^k \cdot (|\Args| + |R|))$ time, so the problem is fixed-parameter tractable in $k$, while the instances of Theorem~\ref{thm:grounded} have $k = 2n$. In the review with $M = \{\beta\}$ and the priority of Table~\ref{tab:activations}, $k = 2$ and there are four activations to try. Under both readings, $\{\beta\}$, $\{\alpha,\beta\}$, and $\{\alpha,\beta,\gamma\}$ reject $t$, and $\{\beta,\gamma\}$ accepts it. Ten optional tracks would require $1024$ such tests. For the other semantics, hardness holds already for $k = 0$, so a single test can be hard. For an institution, worst-case computational hardness alone therefore offers limited practical protection against manipulation, as known from voting \citep{bartholdi1989} and from corruption in strategic argumentation \citep{maher2016}.

Second, skeptical variants. Skeptical complete acceptance coincides with grounded acceptance, so it has the complexity of Theorems~\ref{thm:grounded} and~\ref{thm:nomandatory}. For stable and preferred semantics, the single-perspective restriction shows that the skeptical variants are coNP-hard and $\Pi_2^p$-hard \citep{dvorak2018complexity}, and guessing the activation places them in $\Sigma_2^p$ and $\Sigma_3^p$. Their exact complexity is open.

Third, an activation selects one of at most $2^{|\Persps|}$ defeat relations. Under removal, these are subsets of $R$, like the completions of an incomplete framework with uncertain attacks \citep{Baumeister2021}. Under reversal, every attack keeps its conflict but may change direction, like the conflicts of unknown direction in control frameworks \citep{Dimopoulos2018}. So $\AM$ asks for possible acceptance over a restricted family of completions, as studied for constrained incomplete frameworks \citep{mailly2021}; here the family is generated by perspectives. Possible credulous grounded acceptance in incomplete frameworks is NP-complete \citep{Baumeister2021}, and Theorem~\ref{thm:grounded} shows that the hardness survives the restriction to perspective-generated families. But an incomplete framework describes uncertainty, while an activation describes control.

\section{\uppercase{Related Work}}
\label{sec:related}

\paragraph{Values and preferences.} Value-based argumentation is the closest formal relative of our model \citep{benchCapon2003}. Subjective acceptance already asks whether some audience accepts a target \citep{benchCapon2007audiences,dunneBenchCapon2004}. But an audience reranks values, while an activation switches perspectives off, and Corollary~\ref{cor:reach} shows that the reachable outcomes differ. Removal and reversal come from preference-based argumentation, where the preference is given \citep{Amgoud2002,amgoudVesic2011,amgoud2014,PrakkenModgil2013,kaci2021}. We study them when an agent controls which attacks are blocked, and we justify reversal for absent perspectives by a burden-of-proof reading in the spirit of Carneades \citep{gordon2007}. Extended argumentation frameworks argue about preferences inside the framework \citep{modgil2009}, and resolution-based semantics choose a direction for each mutual attack \citep{baroni2011resolution}.

\paragraph{Choosing a framework.} Table~\ref{tab:comparison} compares our model with the closest frameworks. Dynamic argumentation frameworks activate arguments based on evidence, so an inactive argument leaves the framework \citep{rotstein2010Dynamic}. Control argumentation frameworks let an agent select control arguments so that a target is accepted despite uncertainty \citep{Dimopoulos2018,niskanen2020}. Incomplete frameworks reason over completions \citep{Baumeister2021,mailly2021}. Extension enforcement changes a framework so that a given set becomes an extension \citep{baumann2010,wallner2017}. Weighted argument systems allow attacks of bounded total weight to be disregarded \citep{dunne2011}. In all of these, the change concerns arguments or single attacks, or comes with a budget. In our model, whole perspectives are switched together.

\begin{table}[h]
\caption{What can change in related frameworks, and who decides. The other components are fixed.}
\label{tab:comparison}
\centering
\small
\begin{tabular}{@{}lp{6cm}l@{}}
\toprule
Framework & What can change & Who decides \\
\midrule
Value-based & order of the values & audience \\
Control & control arguments and their attacks & agent \\
 & uncertain part & nobody \\
Incomplete & uncertain arguments, attacks & nobody \\
Ours & active perspectives & agent \\
\bottomrule
\end{tabular}
\end{table}

\paragraph{Strategic argumentation.} Argumentation mechanism design studies agents who may hide arguments, and asks when revealing them truthfully is a dominant strategy \citep{rahwan2008}. Deciding which move to make in a strategic dialogue is NP-complete \citep{governatori2014}, and the resistance of strategic argumentation to corruption has been analysed \citep{maher2016}. Rationalisation asks whether the frameworks of several agents can be explained by one attack relation and value orderings \citep{Airiau2017}. Our agent hides nothing and adds nothing.

\paragraph{Context-dependent defeat.} CDAFs model defeat that varies with external circumstances. When their defeat functions reduce to value orderings is studied in \citep{sadowskiSafa2026}. That question concerns expressiveness; here we ask a strategic question.

\paragraph{Multi-agent AI systems.} Systems built on language models increasingly use argumentation among agents. Examples are multi-agent debate \citep{du2024}, dialectical refinement among agents for classifying argument components \citep{baba2026}, and agent memory that reconciles goal-specific encodings of one experience by argumentation \citep{rashomon2026}. These systems fix neither an attack relation nor a defeat function, so our model does not apply to them directly. But which agents or perspectives are consulted is a design parameter there, and a version of our question arises once an agent controls it.

\section{\uppercase{Conclusion}}
\label{sec:conclusion}

We studied perspective activation as a form of strategic control in abstract argumentation. An agent chooses which perspectives participate in evaluating a fixed set of arguments, while the institution determines their priority. In our review example, no priority can secure acceptance of the target while its own perspective is active, yet silencing that perspective can make acceptance possible.

The effect of activation depends on how blocked attacks are treated. Removal can accept arguments that attack each other. Reversal keeps extensions conflict-free, but a blocked objection counts against its source. With unequal priorities, each reading can allow a win that the other does not. Finding a winning activation for credulous acceptance is NP-complete under both readings. For grounded semantics, it is fixed-parameter tractable in the number of optional perspectives.

For someone who designs a review procedure, the results suggest three points. First, it matters which perspectives are mandatory: under removal, an agent who may silence every perspective always wins. Second, the treatment of objections from absent perspectives should be decided and announced in advance, because it can change the outcome. Third, computational hardness is a weak safeguard: with few optional perspectives and grounded semantics, an agent can try all activations.

Our analysis isolates this mechanism in an abstract, single-agent setting with fixed priorities and cost-free activation. It does not address how perspectives and attacks arise in practice, or how often such opportunities occur. These limits suggest the next steps. Activation costs and quorum rules would show which manipulations remain when convening a track is not free. Shared control over perspectives would lead to a game, where one can ask whether an equilibrium exists. Structured argumentation would explain where the attacks come from. The exact complexity of skeptical acceptance under preferred and stable semantics is also open.

\newpage

\bibliographystyle{unsrtnat}
\bibliography{references}

@article{dung1995,
    title = {On the acceptability of arguments and its fundamental role in nonmonotonic reasoning, logic programming and n-person games},
    journal = {Artificial Intelligence},
    volume = {77},
    number = {2},
    pages = {321-357},
    year = {1995},
    issn = {0004-3702},
    doi = {https://doi.org/10.1016/0004-3702(94)00041-X},
    url = {https://www.sciencedirect.com/science/article/pii/000437029400041X},
    author = {Phan Minh Dung}
}

@ARTICLE{benchCapon2003,
  author={Bench-Capon, Trevor J. M.},
  journal={Journal of Logic and Computation}, 
  title={Persuasion in Practical Argument Using Value-based Argumentation Frameworks}, 
  year={2003},
  volume={13},
  number={3},
  pages={429-448},
  doi={10.1093/logcom/13.3.429}
}

@incollection{baroni2018,
  author       = {Pietro Baroni and Martin W.\ A.\ Caminada and Massimiliano Giacomin},
  title        = {Abstract Argumentation Frameworks and Their Semantics},
  booktitle    = {Handbook of Formal Argumentation},
  editor       = {Pietro Baroni and Dov M. Gabbay and Massimiliano Giacomin and Leendert van der Torre},
  publisher    = {College Publications},
  address      = {London, UK},
  year         = {2018},
  pages        = {159--236}
}

@article{amgoud2014,
    title = {Rich preference-based argumentation frameworks},
    journal = {International Journal of Approximate Reasoning},
    volume = {55},
    number = {2},
    pages = {585-606},
    year = {2014},
    issn = {0888-613X},
    doi = {https://doi.org/10.1016/j.ijar.2013.10.010},
    url = {https://www.sciencedirect.com/science/article/pii/S0888613X13002326},
    author = {Leila Amgoud and Srdjan Vesic}
}

@article{modgil2009,
    title = {Reasoning about preferences in argumentation frameworks},
    journal = {Artificial Intelligence},
    volume = {173},
    number = {9-10},
    pages = {901-934},
    year = {2009},
    issn = {0004-3702},
    doi = {https://doi.org/10.1016/j.artint.2009.02.001},
    url = {https://www.sciencedirect.com/science/article/pii/S0004370209000162},
    author = {Sanjay Modgil}
}

@inproceedings{Dimopoulos2018,
  author    = {Yannis Dimopoulos and Jean-Guy Mailly and Pavlos Moraitis},
  title     = {Control Argumentation Frameworks},
  booktitle = {Proceedings of the Thirty-Second AAAI Conference on Artificial Intelligence (AAAI)},
  publisher = {AAAI Press},
  year      = {2018},
  pages     = {4678--4685},
  doi       = {10.1609/aaai.v32i1.11583}
}

@article{Amgoud2002,
  author    = {Amgoud, Leila and Cayrol, Claudette},
  title     = {Inferring from Inconsistency in Preference-Based Argumentation Frameworks},
  journal   = {Journal of Automated Reasoning},
  year      = {2002},
  volume    = {29},
  number    = {2},
  pages     = {125--169},
  doi       = {10.1023/A:1021603608656},
  url       = {https://doi.org/10.1023/A:1021603608656},
  issn      = {1573-0670}
}

@article{dunne2011,
    title = {Weighted argument systems: Basic definitions, algorithms, and complexity results},
    journal = {Artificial Intelligence},
    volume = {175},
    number = {2},
    pages = {457-486},
    year = {2011},
    issn = {0004-3702},
    doi = {https://doi.org/10.1016/j.artint.2010.09.005},
    url = {https://www.sciencedirect.com/science/article/pii/S0004370210001542},
    author = {Paul E. Dunne and Anthony Hunter and Peter McBurney and Simon Parsons and Michael Wooldridge}
}

@inproceedings{rotstein2010Dynamic,
author = {Rotstein, Nicol\'{a}s D. and Moguillansky, Mart\'{\i}n O. and Garc\'{\i}a, Alejandro J. and Simari, Guillermo R.},
title = {A Dynamic Argumentation Framework},
year = {2010},
isbn = {9781607506188},
publisher = {IOS Press},
address = {NLD},
booktitle = {Proceedings of the 2010 Conference on Computational Models of Argument: Proceedings of COMMA 2010},
pages = {427--438},
numpages = {12}
}

@article{Baumeister2021,
title = {Acceptance in incomplete argumentation frameworks},
journal = {Artificial Intelligence},
volume = {295},
pages = {103470},
year = {2021},
issn = {0004-3702},
doi = {https://doi.org/10.1016/j.artint.2021.103470},
url = {https://www.sciencedirect.com/science/article/pii/S0004370221000217},
author = {Dorothea Baumeister and Matti J{\"a}rvisalo and Daniel Neugebauer and Andreas Niskanen and J{\"o}rg Rothe}
}

@article{PrakkenModgil2013,
title = {A general account of argumentation with preferences},
journal = {Artificial Intelligence},
volume = {195},
pages = {361-397},
year = {2013},
issn = {0004-3702},
doi = {https://doi.org/10.1016/j.artint.2012.10.008},
url = {https://www.sciencedirect.com/science/article/pii/S0004370212001361},
author = {Sanjay Modgil and Henry Prakken}
}

@article{Airiau2017,
  author  = {St{\'e}phane Airiau and Elise Bonzon and Ulle Endriss and Nicolas Maudet and Julien Rossit},
  title   = {Rationalisation of Profiles of Abstract Argumentation Frameworks: Characterisation and Complexity},
  journal = {Journal of Artificial Intelligence Research},
  year    = {2017},
  volume  = {60},
  pages   = {149--177},
  doi     = {10.1613/jair.5436}
}

@article{caminadaAmgoud2007,
  author  = {Martin Caminada and Leila Amgoud},
  title   = {On the evaluation of argumentation formalisms},
  journal = {Artificial Intelligence},
  year    = {2007},
  volume  = {171},
  number  = {5-6},
  pages   = {286--310},
  doi     = {10.1016/j.artint.2007.02.003}
}

@inproceedings{rashomon2026,
  title={Rashomon Memory: Towards Argumentation-Driven Retrieval for Multi-Perspective Agent Memory},
  author={Sadowski, Albert and Chudziak, Jaros{\l}aw A},
  booktitle={International Workshop on Explainable, Trustworthy, and Responsible AI and Multi-Agent Systems},
  pages={369--387},
  year={2026},
  organization={Springer},
  doi={0.1007/978-3-032-38436-2_19}
}

@inproceedings{baba2026,
  title     = {Multi-agent Dialectical Refinement for Enhanced Argument Classification},
  author    = {Jakub B\k{a}ba and Jaros{\l}aw A. Chudziak},
  booktitle = {Intelligent Information and Database Systems (ACIIDS 2026), Part I},
  series    = {Lecture Notes in Computer Science},
  volume    = {16530},
  pages     = {139--152},
  publisher = {Springer},
  year      = {2026},
  doi       = {10.1007/978-981-92-0071-9_10},
  url       = {https://doi.org/10.1007/978-981-92-0071-9_10}
}

@incollection{kaci2021,
  author    = {Souhila Kaci and Leendert van der Torre and Srdjan Vesic and Serena Villata},
  title     = {Preference in Abstract Argumentation},
  booktitle = {Handbook of Formal Argumentation},
  editor    = {Dov Gabbay and Massimiliano Giacomin and Guillermo R. Simari and Matthias Thimm},
  volume    = {2},
  pages     = {211--248},
  publisher = {College Publications},
  year      = {2021}
}

@inproceedings{rahwan2008,
  author    = {Iyad Rahwan and Kate Larson},
  title     = {Mechanism Design for Abstract Argumentation},
  booktitle = {Proceedings of the 7th International Joint Conference on Autonomous Agents and Multiagent Systems (AAMAS)},
  publisher = {IFAAMAS},
  pages     = {1031--1038},
  year      = {2008}
}

@inproceedings{governatori2014,
  author    = {Guido Governatori and Francesco Olivieri and Simone Scannapieco and Antonino Rotolo and Matteo Cristani},
  title     = {Strategic Argumentation is {NP}-Complete},
  booktitle = {Proceedings of the 21st European Conference on Artificial Intelligence (ECAI)},
  publisher = {IOS Press},
  pages     = {399--404},
  year      = {2014},
  doi       = {10.3233/978-1-61499-419-0-399}
}

@article{wallner2017,
  author  = {Johannes P. Wallner and Andreas Niskanen and Matti J{\"a}rvisalo},
  title   = {Complexity Results and Algorithms for Extension Enforcement in Abstract Argumentation},
  journal = {Journal of Artificial Intelligence Research},
  volume  = {60},
  pages   = {1--40},
  year    = {2017},
  doi     = {10.1613/jair.5415}
}

@inproceedings{mailly2021,
  author    = {Jean-Guy Mailly},
  title     = {Constrained Incomplete Argumentation Frameworks},
  booktitle = {Symbolic and Quantitative Approaches to Reasoning with Uncertainty (ECSQARU)},
  series    = {Lecture Notes in Computer Science},
  volume    = {12897},
  publisher = {Springer},
  pages     = {103--116},
  year      = {2021},
  doi       = {10.1007/978-3-030-86772-0_8}
}

@inproceedings{baumann2010,
  author    = {Ringo Baumann and Gerhard Brewka},
  title     = {Expanding Argumentation Frameworks: Enforcing and Monotonicity Results},
  booktitle = {Computational Models of Argument: Proceedings of COMMA 2010},
  publisher = {IOS Press},
  pages     = {75--86},
  year      = {2010},
  doi       = {10.3233/978-1-60750-619-5-75}
}

@inproceedings{niskanen2020,
  author    = {Andreas Niskanen and Daniel Neugebauer and Matti J{\"a}rvisalo},
  title     = {Controllability of Control Argumentation Frameworks},
  booktitle = {Proceedings of the Twenty-Ninth International Joint Conference on Artificial Intelligence (IJCAI)},
  pages     = {1855--1861},
  year      = {2020},
  doi       = {10.24963/ijcai.2020/257}
}

@inproceedings{du2024,
  author    = {Yilun Du and Shuang Li and Antonio Torralba and Joshua B. Tenenbaum and Igor Mordatch},
  title     = {Improving Factuality and Reasoning in Language Models through Multiagent Debate},
  booktitle = {Proceedings of the 41st International Conference on Machine Learning (ICML)},
  series    = {Proceedings of Machine Learning Research},
  volume    = {235},
  pages     = {11733--11763},
  publisher = {PMLR},
  year      = {2024},
  url       = {https://proceedings.mlr.press/v235/du24e.html}
}

@inproceedings{dunneBenchCapon2004,
  author    = {Paul E. Dunne and Trevor J. M. Bench-Capon},
  title     = {Complexity in Value-Based Argument Systems},
  booktitle = {Logics in Artificial Intelligence (JELIA 2004)},
  series    = {Lecture Notes in Computer Science},
  volume    = {3229},
  publisher = {Springer},
  pages     = {360--371},
  year      = {2004}
}

@inproceedings{sadowskiSafa2026,
  author    = {Albert Sadowski and Jaros{\l}aw A. Chudziak},
  title     = {From Contexts to Values: Context-Dependent Defeat in Abstract Argumentation},
  booktitle = {Proceedings of the Sixth International Workshop on Systems and Algorithms for Formal Argumentation (SAFA 2026)},
  series    = {CEUR Workshop Proceedings},
  volume    = {4262},
  pages     = {40--48},
  publisher = {CEUR-WS.org},
  year      = {2026},
  url       = {https://ceur-ws.org/Vol-4262/}
}

@incollection{dvorak2018complexity,
  author    = {Wolfgang {Dvo\v{r}\'ak} and Paul E. Dunne},
  title     = {Computational Problems in Formal Argumentation and Their Complexity},
  booktitle = {Handbook of Formal Argumentation},
  editor    = {Pietro Baroni and Dov M. Gabbay and Massimiliano Giacomin and Leendert van der Torre},
  publisher = {College Publications},
  year      = {2018},
  pages     = {631--687}
}

@article{bartholdi1989,
  author  = {John J. {Bartholdi III} and Craig A. Tovey and Michael A. Trick},
  title   = {The Computational Difficulty of Manipulating an Election},
  journal = {Social Choice and Welfare},
  volume  = {6},
  number  = {3},
  pages   = {227--241},
  year    = {1989}
}

@article{gordon2007,
  author  = {Thomas F. Gordon and Henry Prakken and Douglas Walton},
  title   = {The {Carneades} Model of Argument and Burden of Proof},
  journal = {Artificial Intelligence},
  volume  = {171},
  number  = {10--15},
  pages   = {875--896},
  year    = {2007},
  doi     = {10.1016/j.artint.2007.04.010}
}

@inproceedings{amgoudVesic2011,
  author    = {Leila Amgoud and Srdjan Vesic},
  title     = {Two Roles of Preferences in Argumentation Frameworks},
  booktitle = {Symbolic and Quantitative Approaches to Reasoning with Uncertainty (ECSQARU)},
  series    = {Lecture Notes in Computer Science},
  volume    = {6717},
  publisher = {Springer},
  pages     = {86--97},
  year      = {2011},
  doi       = {10.1007/978-3-642-22152-1_8}
}

@inproceedings{maher2016,
  author    = {Michael J. Maher},
  title     = {Resistance to Corruption of Strategic Argumentation},
  booktitle = {Proceedings of the Thirtieth AAAI Conference on Artificial Intelligence (AAAI)},
  publisher = {AAAI Press},
  pages     = {1030--1036},
  year      = {2016},
  doi       = {10.1609/aaai.v30i1.10090}
}

@article{baroni2007principles,
  author  = {Pietro Baroni and Massimiliano Giacomin},
  title   = {On Principle-Based Evaluation of Extension-Based Argumentation Semantics},
  journal = {Artificial Intelligence},
  volume  = {171},
  number  = {10--15},
  pages   = {675--700},
  year    = {2007},
  doi     = {10.1016/j.artint.2007.04.004}
}

@article{baroni2011resolution,
  author  = {Pietro Baroni and Paul E. Dunne and Massimiliano Giacomin},
  title   = {On the Resolution-Based Family of Abstract Argumentation Semantics and Its Grounded Instance},
  journal = {Artificial Intelligence},
  volume  = {175},
  number  = {3--4},
  pages   = {791--813},
  year    = {2011},
  doi     = {10.1016/j.artint.2010.11.005}
}

@article{benchCapon2007audiences,
  author  = {Trevor J. M. Bench-Capon and Sylvie Doutre and Paul E. Dunne},
  title   = {Audiences in Argumentation Frameworks},
  journal = {Artificial Intelligence},
  volume  = {171},
  number  = {1},
  pages   = {42--71},
  year    = {2007},
  doi     = {10.1016/j.artint.2006.10.013}
}

@article{bartholdi1992,
  author  = {John J. {Bartholdi III} and Craig A. Tovey and Michael A. Trick},
  title   = {How Hard Is It to Control an Election?},
  journal = {Mathematical and Computer Modelling},
  volume  = {16},
  number  = {8--9},
  pages   = {27--40},
  year    = {1992},
  doi     = {10.1016/0895-7177(92)90085-Y}
}

@article{atkinson2017,
  author  = {Katie Atkinson and Pietro Baroni and Massimiliano Giacomin and Anthony Hunter and Henry Prakken and Chris Reed and Guillermo R. Simari and Matthias Thimm and Serena Villata},
  title   = {Towards Artificial Argumentation},
  journal = {AI Magazine},
  volume  = {38},
  number  = {3},
  pages   = {25--36},
  year    = {2017},
  doi     = {10.1609/aimag.v38i3.2704}
}

\end{document}